\pdfoutput=1
\documentclass[11pt,a4paper]{article}
\usepackage[margin=23mm,top=23mm,bottom=23mm,headheight=15pt]{geometry}
\usepackage[T1]{fontenc}
\usepackage{lmodern,textcomp,graphicx,booktabs,array,xcolor,fancyhdr,titlesec,cite}
\definecolor{navy}{HTML}{152F43}
\definecolor{sea}{HTML}{006D68}
\usepackage[colorlinks=true,linkcolor=sea,citecolor=sea,urlcolor=sea,pdfauthor={Hoshinori Kanazawa},pdftitle={AKAGO: Mapping infant sensorimotor experience with a single RGB-D smartphone},pdfsubject={},pdfkeywords={},pdfcreator={LaTeX}]{hyperref}
\titleformat{\section}{\sffamily\bfseries\Large\color{navy}}{}{0pt}{}
\titleformat{\subsection}{\sffamily\bfseries\large\color{sea}}{}{0pt}{}
\titleformat{\subsubsection}{\sffamily\bfseries\normalsize\color{navy}}{}{0pt}{}
\titlespacing*{\section}{0pt}{12pt}{6pt}
\titlespacing*{\subsection}{0pt}{10pt}{4pt}
\titlespacing*{\subsubsection}{0pt}{8pt}{3pt}
\newcommand{\dg}{\textdegree}
\newcommand{\plate}[4]{\clearpage\phantomsection\label{plate#1}\addcontentsline{toc}{subsection}{Figure #1. #2}\noindent{\sffamily\bfseries\large\color{sea}Figure #1\quad\color{navy}#2\par}\vspace{7pt}\centerline{\includegraphics[width=#3\linewidth,height=.71\textheight,keepaspectratio]{figures/f#1.pdf}}\vspace{8pt}{\small\noindent #4\par}}
\newcommand{\svCrawl}{1}
\newcommand{\svHandRegard}{2}
\newcommand{\svBlocks}{3}
\newcommand{\svWalkRooms}{4}
\newcommand{\svWalkHMC}{5}
\newcommand{\svRoll}{6}
\newcommand{\svInfantHMC}{7}
\newcommand{\svBallSearch}{8}
\newcommand{\svReach}{9}
\newcommand{\svMobile}{10}
\newcommand{\svrow}[6]{#1 & #2 & #3 & #4 & #5 & #6\\}
\begin{document}
\thispagestyle{plain}
{\sffamily\bfseries\fontsize{21}{25}\selectfont\color{navy}\raggedright AKAGO: Mapping infant sensorimotor\\experience with a single RGB-D smartphone\par}
\vspace{8pt}
{\sffamily\noindent\textbf{Hoshinori Kanazawa}\par
\small\noindent Graduate School of Information Science and Technology, The University of Tokyo, Tokyo, Japan\\
\href{mailto:kanazawa@isi.imi.i.u-tokyo.ac.jp}{kanazawa@isi.imi.i.u-tokyo.ac.jp}\par}
\section{Abstract}
As an infant moves, skin contact, muscle length and the visual scene change together. Recording these changes together during everyday movement in natural environments is difficult. AKAGO enables such recording with colour and depth images from a single smartphone, without markers or sensors on the infant. From these images, AKAGO reconstructs the infant's body as an individual body surface and a musculoskeletal model, together with tracked objects and an optional scan of the room. The reconstruction gives contact on the body surface, the lengths of 162 muscles and a virtual view from the head on one time axis. These quantities describe physical conditions relevant to the infant's touch, proprioception and vision. Reconstructed joint positions agreed with concurrent multi-view markerless motion capture to within a few centimetres, and the virtual view was compared with images from a head-mounted camera. The quantified sensorimotor record allows recurring infant behaviours to be retrieved without defining them in advance. Because nothing is attached to the infant, AKAGO could be used at home, in hospital and in other natural environments, and may support developmental research and clinical practice.

\section{Introduction}
Infants frequently touch their own bodies and the surfaces around them~\cite{rochat1997,dimercurio2018}. A small change in posture during a kick or a roll changes which parts of the skin are in contact, which muscles lengthen and what is in the field of view. The relation between movement and its sensory consequences is of particular interest early in development~\cite{haddersalgra2018}. In animal models, sensory feedback from self-generated movement contributes to the organisation of spinal and somatosensory circuits~\cite{petersson2003,khazipov2004,inacio2016}.

In human infants, these consequences are difficult to record together, because one movement changes the conditions for touch, proprioception and vision at several body sites at the same time. Wearable sensors and head-mounted cameras record parts of movement and visual experience~\cite{franchak2021,long2024}. Attaching several of them to an infant in natural environments without restricting movement is often impractical.

A second difficulty is that many questions arise only after the recording. Video coded for events chosen in advance, such as hand-to-mouth movements, keeps only those events. It cannot answer later questions about the rest of the body or about other events. A continuous record of a few selected variables has the same limitation. If the geometry of the moving body and its surroundings is kept, events and variables can be defined after a question has been formulated.

Camera-based methods already measure parts of this geometry. Video-based pose estimation gives joint trajectories in infants~\cite{gama2025,sotoodeh2026,chambers2020,groos2022}, and smartphone recordings are used for biomechanical analysis~\cite{uhlrich2023,peiffer2026}. Home videos have been used to describe caregiver--child proximity and mutual visibility~\cite{weng2025}. Calibrated playroom recordings combined with manual annotations relate infant movement to objects and surfaces~\cite{han2024}. Multi-view systems recover infant kinematics and body shape~\cite{joshi2026,dardaman2026}, and one of them also estimates the field of view from head orientation~\cite{dardaman2026}. Infant body models have also been fitted to colour and depth (RGB-D) sequences~\cite{hesse2018,hesse2020}.

Other studies use measured movement to drive a model of the body. Musculoskeletal simulation has been used to study the organisation of sensorimotor information in neonates and infants~\cite{kanazawa2023}. L\'opez and colleagues reconstructed infant movement from multiple camera views and replayed it on robotic and simulated bodies to generate sensory signals~\cite{lopez2026}. Body-surface and musculoskeletal models have also been combined to map movement in fetal cine MRI~\cite{kanazawa2026fetal}.

AKAGO (Anatomical and Kinematic Analysis from Geometric Observations) takes colour and depth images from one handheld smartphone in natural environments. It returns three time series on a common time axis. The first is contact between the infant's body surface and the body itself, tracked objects and the support surface. Throughout the text, contact means that two reconstructed surfaces are closer than a set distance. It is a geometric measure and not a measurement of physical contact, pressure or touch. The second is the lengths of 162 muscles in an infant musculoskeletal model. The third is a rendered view from the infant's head, which shows what is in the field of view. Depth places the individual body surface and nearby objects at a common physical scale. The same estimated movement drives the musculoskeletal model and a virtual camera that follows the head. Because the full geometry is stored, events and variables can be defined after the recording.

\section{Results}
\subsection{Reconstruction of infant movement and multimodal information}
A handheld phone records colour and depth images of the moving infant (\hyperref[plate1]{Fig.~1}, step 1). The same images, or a short recording around the infant, give an individual body surface of about 110,000 vertices, compared with 6,890 in the template of the body model. An optional room scan is used as the background of the view from the head. Without it, the surroundings are reconstructed from the recording itself.

An infant body model is fitted to the colour and depth images of each frame (\hyperref[plate1]{Fig.~1}, step 2). The body model follows the movement, including parts of the surface hidden from the camera, and tracked objects are placed in the same metric space. The individual body surface replaces the template surface of the model. For each frame at 30~Hz, the result gives the pose of the individual body, 70 generalised coordinates of a musculoskeletal model, the lengths of 162 muscles, the distance from every surface vertex to the infant's own body, to tracked objects and to the support surface, and a rendering of the scene from the head. These vertices sample one continuous surface and are not independent measurements.

Contact with another body segment, with a tracked object and with the support surface is counted when the distance is less than 2, 3 and 4.5~cm, respectively. The figures label these three types of contact as proximity. Inverse kinematics in OpenSim~\cite{delp2007,seth2018} gives the muscle lengths in a scaled model. A virtual camera near the midpoint of the eyes renders a 110\dg{} view along the head direction. A frame selected by one of these quantities also gives the other quantities at the same time. The reconstruction ran on a workstation.

The supplementary videos show the reconstruction in other postures and settings (\hyperref[table1]{Table~1}). Coverage depended on posture and framing. Limbs outside the image cannot be assessed reliably, for example the legs below the lower image border in a bouncer (Supplementary Video~\svHandRegard).

\begin{table}[tbp]\footnotesize
\phantomsection\label{table1}
\begin{minipage}{\linewidth}
{\sffamily\bfseries\color{sea}Table 1\quad\color{navy}Supplementary videos}\par\vspace{4pt}
\renewcommand{\arraystretch}{1.05}
\setlength{\tabcolsep}{4pt}\begin{tabular}{@{}r >{\raggedright\arraybackslash}p{0.34\linewidth} l l r >{\raggedright\arraybackslash}p{0.345\linewidth}@{}}\toprule
SV & Scene, posture and objects & \shortstack[l]{Room\\scan} & \shortstack[l]{Head\\camera} & \shortstack[r]{Length\\(s)} & What the video shows\\\midrule
\svrow{\svCrawl}{Crawling, kneeling and pulling to stand}{No}{No}{64}{Changes in posture and location}
\svrow{\svHandRegard}{Reclining in a bouncer}{Yes}{No}{106}{Hands entering the head-referenced view}
\svrow{\svBlocks}{Sitting with two blocks}{Yes}{No}{36}{Seated posture and hand--block proximity}
\svrow{\svWalkRooms}{Toddler walking}{2 rooms}{No}{85}{Walking from one room to another}
\svrow{\svWalkHMC}{Child aged 3 years walking}{Yes}{Yes}{116}{Head-referenced view beside the head camera}
\svrow{\svRoll}{Child aged 3 years rolling forwards}{Yes}{No}{13}{Rapid rotation of the whole body}
\svrow{\svInfantHMC}{Infant aged about 3 months, bouncer}{Yes}{Yes}{30}{Head-referenced view beside the head camera}
\svrow{\svBallSearch}{Supine with a ball}{Yes}{No}{138}{Hand near the ball, ball in view (Fig.~1)}
\svrow{\svReach}{Supine, reaching for a ball}{Yes}{No}{110}{Reaching for an object}
\svrow{\svMobile}{Supine in a cot, mobile}{Yes}{No}{100}{Hanging toys in the head-referenced view}
\bottomrule
\end{tabular}\par\vspace{4pt}
{\footnotesize Each video has eight synchronised panels. The upper row shows the colour image, the virtual scene from the recording camera, an orbiting view and a view rotating about the body's long axis, which is replaced by the head-camera image in Supplementary Videos~\svWalkHMC{} and~\svInfantHMC. The lower row shows length changes of the muscles with bands of proximity for each body part, surface proximity on the body, the musculoskeletal model and the head-referenced view. Display thresholds and the extent of the head-referenced view are stated in each video and can differ from those in Methods. Without a room scan, the surroundings were reconstructed from the recording itself. Supplementary Videos~\svCrawl{} and \svBlocks--\svRoll{} used an earlier version of the reconstruction.\par}
\end{minipage}
\end{table}

\subsection{Agreement with concurrent multi-view motion capture}
Three supine recordings (lasting 200, 120 and 138~s) were compared with a second markerless estimate of the movement. Six fixed cameras placed alongside the phone recorded the same movement, and Captury (The Captury GmbH) estimated the body pose from these videos. Captury measurements did not enter the reconstruction.

After rigid alignment in each frame, the orientation difference of the eight limb segments was 12.5 $\pm$ 7.7\dg{} (mean $\pm$ SD over the frames and segments of the three recordings, median 11.0\dg). The position difference of the 12 limb joints was 16.2 $\pm$ 9.3~mm (median 14.7~mm). For reference segment lengths of 76--105~mm, independent displacements of about 16~mm at both ends of a segment correspond to 12--17\dg. For adult segments of 250--400~mm, the same displacements correspond to 3--5\dg. The thigh had the largest orientation differences in all three recordings (\hyperref[plate2]{Fig.~2a}).

Knee flexion agreed more consistently than elbow flexion. The absolute difference in flexion was 10.0 $\pm$ 8.5\dg{} at the knees and 12.5 $\pm$ 9.4\dg{} at the elbows (mean $\pm$ SD over both sides and the three recordings, medians 7.9\dg{} and 10.6\dg). Correlations between the two estimates ranged from 0.88 to 0.94 at the knees and from 0.45 to 0.99 at the elbows. The lowest elbow correlation came from the right arm in the 120-s recording, which stayed flexed with little movement (SD of 6\dg{} in the reference). \hyperref[plate2]{Figure~2b} shows the 20-s interval of a 45-s excerpt with the highest mean correlation across the two knees.

Fitting with depth gave smaller differences than fitting to colour images alone (\hyperref[plate2]{Fig.~2c}). For this comparison, the same infant body model was fitted frame by frame with and without depth. Over the last 80\% of each recording, the fit with depth gave smaller median orientation differences than the fit without depth in all three recordings. In the 200-s recording, the framewise fit with depth also gave smaller differences than the full reconstruction, which adds temporal information, for both orientation (9.7\dg{} versus 10.4\dg) and flexion (7.7\dg{} versus 11.3\dg).

Four published methods that estimate body pose from single colour images were applied without adaptation~\cite{sarandi2024,goel2023,fiche2026,chatzichristodoulou2025}. Across the five colour-only estimates and three recordings, median orientation differences ranged from 15.2\dg{} to 33.2\dg. The full reconstruction gave 10.4--11.6\dg. Median absolute flexion differences pooled across knees and elbows were 10.9--47.4\dg{} for the colour-only estimates and 7.5--11.3\dg{} for the full reconstruction. At single joints, at least one colour-only method gave a smaller median absolute flexion difference than the full reconstruction in 5 of the 12 combinations of recording, side and joint.

The position and orientation of the whole body drifted over each recording. The alignment in each frame removes this drift. When one transformation was estimated over the first 20\% of each recording and then held fixed, the median rotational difference increased from 1.4--2.7\dg{} in the first 20~s to 6.0--13.3\dg{} in the last 20~s. The median position difference increased from 22--24~mm to 98--213~mm.

Part of the segment orientation difference was constant over a recording. When one rotation per segment was estimated from the first half of each recording and removed in the second half, the median orientation difference in the second half decreased from 10.2--11.7\dg{} to 6.7--7.4\dg.

\subsection{Self-contact and contact with objects}
Contact summed over a recording shows where on the body each type of contact occurred (\hyperref[plate3]{Fig.~3}). In the example recording, an adult presented a ball to a supine infant. The analysis covered 1,792 frames (about 60~s). The right hand and the right wrist were in contact with another body segment in 18\% and 16\% of the frames, mostly near the head. For the left hand and wrist, the fractions were 1\% or less. The left forearm, wrist and hand, the right forearm and the left shank came into contact with the ball.

Contact with the support surface depends on the fitted body shape and on the reconstructed support surface. The phone is held above the infant and does not see the back resting on the bedding. All three types of contact are geometric. Touch and pressure were not measured.

\subsection{Muscle length changes}
The joint angles of the fitted pose drive the scaled musculoskeletal model, and OpenSim gives the length of each of the 162 muscles in each frame (\hyperref[plate5]{Fig.~5b}). These lengths come from the fitted joint configuration. They describe one mechanical contribution to proprioception and do not show the activity of sensory receptors.

Sudden steps in muscle length remained in some frames. In the three recordings with concurrent motion capture, at least one of the 162 muscles changed length by 3~mm or more between successive frames in 3--9\% of frames. Such steps can come from sudden changes in the fitted pose and from switches between inverse-kinematics solutions.

\subsection{View from the head}
The reconstructed head pose places a virtual camera in the reconstructed scene. The rendered view shows the infant's own body, tracked objects and the room along the head direction (\hyperref[plate4]{Fig.~4a}). Occupancy maps show how often the hands, arms, legs and feet, trunk and ball were in each direction of the view over a recording (\hyperref[plate4]{Fig.~4c}). Supplementary Videos~\svHandRegard{} and~\svMobile{} show the hands and hanging toys in the same view. The view follows the head and does not include eye rotation. Eye movements can change where the infant actually looks~\cite{franchak2024}.

In the example recording, the ball centre was within 30\dg{} of the head direction in 7\% of the frames with a tracked ball position (\hyperref[plate4]{Fig.~4b}). This fraction was 0\% in frames in which any body segment was in contact with the ball (0 of 866 frames) and 15\% in the other frames (115 of 750 frames).

In two other recordings, images from a camera worn on the head were compared with the head direction (Supplementary Videos~\svWalkHMC{} and~\svInfantHMC). For a child aged 3 years walking in a room, 190 of 578 sampled camera frames were located in the reconstructed surroundings. After calibration, the median difference between the camera axis estimated from these images and the axis predicted from the head pose was 9.4\dg{} (90th percentile 17.3\dg, 128 frames). For an infant aged about 3 months in a bouncer, the median difference was 5.2\dg{} (90th percentile 16.0\dg, 162 frames). This value used a focal length adjusted after the room alignment had been inspected. A second comparison in this infant used the direction of the phone seen in the camera image and gave a median difference of 4.7\dg{} (96 frames).

\subsection{Contact, muscle length and ball direction over time}
Contact for each body region, length changes of the 162 muscles and the direction of a tracked object from the head are shown on one time axis (\hyperref[plate5]{Fig.~5b}). In the excerpt shown, the ball was tracked in 785 of the 930 frames. The traces for self-contact and muscle length continued through the gaps in ball tracking. The excerpt was chosen to avoid detected pose discontinuities. A reversed right knee occurred later in the same recording.

\hyperref[plate5]{Figure~5a} shows two frames. In one frame, the left leg is in contact with the ball. In the other, the left hand is in contact with the ball and the right arm lies near the head. In this frame the reconstructed hand surface overlaps the fitted sphere by 1.8~cm, so the real distance between hand and ball is uncertain. The adult moved the ball. Contact alone does not show that the infant reached for it.

\subsection{Search for similar intervals after recording}
Similar 1-s windows were found after recording, without defining events in advance (\hyperref[plate1]{Fig.~1}, step 3). The search used a supine recording with a ball (Supplementary Video~\svBallSearch). Each window was described by contact for each body region, muscle length changes and the direction of the ball. The three groups had equal weight.

The first pair was searched for among windows in which a hand was in contact with the ball while the ball was near the head direction. The hand had to leave the ball between the two windows. In both windows of the pair shown (49.7 and 109.2~s), the right hand was in contact with the ball and the ball was close to the head direction. This pair was among the closest 0.25\% of all window pairs. The second pair (13.8 and 82.8~s) was the closest pair between two time ranges selected after viewing the recording. It was among the closest 2.45\% of pairs. It remained the closest pair in all seven variations of window length, number of components and group weights.

Joint angles were not used in the search. They differed between the paired windows by 10.0\dg{} and 14.2\dg{} on average. These differences were larger than those of 11.5\% and 39.2\% of all window pairs, respectively. The search was exploratory, and its conditions were set after viewing the recording.

\section{Discussion}
AKAGO records the geometry of the whole body first, and events are defined afterwards. An interval selected by one spatial relation, such as contact between a hand and a ball, also gives the contact, muscle lengths and head-referenced directions of the rest of the body at the same time. The behaviour to analyse does not have to be chosen before the recording.

The individual body surface connects two earlier lines of work. Previous studies related infant head orientation to a reconstructed room~\cite{dardaman2026,han2024} and used infant movement to drive musculoskeletal or simulated bodies~\cite{kanazawa2023,lopez2026}. A joint centre alone does not give the distance between a forearm and a toy. Turning the hand can bring the fingers closer to a ball even when the wrist does not move. In AKAGO, depth gives the metric scale, the fitted surface gives the region of the body nearest to the object, and the same pose gives the configuration of the rest of the body. For example, two moments that would both be coded as a hand near a toy can differ in whether the other arm lies near the head.

The effect of a reconstruction error depends on the question. A rigid displacement of the whole body does not change the distances between body parts or the muscle lengths. The drift over a recording does change the distance to a surface registered separately in the room. A misplaced wrist changes the hand--ball distance, the direction of the hand and the lengths of muscles that cross the elbow at the same time. These quantities can covary because of one fitting error.

The comparison with six cameras is limited. It covered three supine recordings, and both systems used related image keypoints. Differences in frame sampling and joint definitions also limit how much of the difference between methods can be attributed to depth. During a 3-s interval in which a foot rested on the ball, the median difference in the position of that ankle was 60~mm. An assessment of the 3-cm contact criterion needs an independent measure of the gap between surfaces, especially when the object hides the limb.

The reconstruction describes physical conditions that can shape sensory input. It does not measure the input itself. Geometric contact does not show pressure or whether the skin actually touched. The head-camera comparisons depend on calibration and on successful localisation, and they do not measure gaze. Muscle lengths come from the fitted joint configuration. They describe one mechanical contribution to proprioception~\cite{proske2012}, and the infant's sensory activity and perception were not observed.

Handheld recording needs an operator who keeps the limbs in view. Differences in framing, posture and objects limit comparisons across infants. Within one recording, which intervals appear similar depends on the variables, scales and time window used in the comparison.

In the retrieved pairs in \hyperref[plate1]{Fig.~1}, windows that were close in contact, muscle length and ball direction differed in joint angles. The original trajectories can be used to ask whether similar configurations were reached by similar movements. Because the sequence of whole-body configurations is stored, recurring patterns can be studied without first naming each movement. Nothing is attached to the infant, so the same procedure could be used at home, in hospital and in other natural environments. Any clinical use would need its own validation.

\section{Methods}
\subsection{Participants and recording conditions}
Nine infants and young children aged 0--3 years took part. The Ethics Committee of the Graduate School of Information Science and Technology, The University of Tokyo, approved the study (\mbox{UT-IST-RE-260803-1}). The approved protocol covers the use of recordings made before the date of approval. A parent of each child gave written informed consent. Images of an infant are shown with parental consent.

The smartphone recordings were made in the participants' homes. One participant can contribute several recordings. Two recordings with a head-mounted camera were used to compare head direction, and the head-mounted images did not enter the body reconstruction. The recordings in Supplementary Videos~\svCrawl, \svWalkRooms{} and~\svRoll{} were reconstructed for display and did not enter the quantitative analyses.

Colour and depth images were recorded with an iPhone (Apple) at 30 frames per second. The ball was mounted on a rod and had a diameter of 55~mm, or 40~mm in the example recording and in Supplementary Video~\svReach.

Three further recordings were acquired in an earlier study of supine infants aged about 3 months~\cite{kanazawa2023}. An Intel RealSense SR300 recorded colour and depth at $640\times480$ pixels. The infants wore optical markers for a separate measurement, but the reconstruction used only the camera images and not the marker coordinates. All displayed scenes and surface maps come from phone recordings.

\subsection{Reconstruction of the body}
Two-dimensional whole-body keypoints~\cite{agma,jiang2024} and depth constrained the fit of a skinned infant body model (SMIL)~\cite{hesse2018,loper2015} to each frame, and the fitted poses were then made consistent over time. Depth images from a short recording around the infant, or from the movement recording itself, supplied an individual coloured surface of about 110,000 vertices that replaced the template surface of 6,890 vertices. Regions not observed in any frame, such as the back resting on the support surface, retained the shape of the body model.

Nine recordings, including the three from the earlier study, and the recording of the walking child were reconstructed with earlier versions of the procedure. Knee or elbow flexion components below $-20$\dg{} were flagged as reversals in the final poses of 11 phone recordings. Such reversals remained in 603 of 41,914 frames across six recordings, and in at most 3.9\% of the frames of any one recording. Further implementation details of the reconstruction, including object tracking, model scaling and room registration, are withheld until peer-reviewed publication.

\subsection{Comparison with multi-view motion capture}
\subsubsection{Reference skeleton and synchronisation}
Two of the three recordings, lasting 200 and 120~s, had also been used during development of the reconstruction. Six GoPro HERO12 cameras (GoPro, San Mateo, CA, USA) recorded at 100 frames per second. Lens distortion and camera poses were calibrated with a board for each session, and the videos were synchronised with each other by audio. Captury Studio Ultimate 2.8.4 (The Captury GmbH, Saarbr\"ucken, Germany) was initialised from triangulated two-dimensional whole-body keypoints~\cite{jiang2024}. Segment lengths, shoulder width and hip width were set to the median distances between triangulated keypoints, averaged over the two sides where applicable. This reference is itself a markerless estimate~\cite{harsted2019}.

The phone and the reference system had separate clocks. A single time offset per recording was chosen to maximise the cross-correlation of limb joint speeds, and reference positions were linearly interpolated to the phone time stamps. Frames missing any of the 12 joint centres in either system were excluded. A least-squares rigid transformation without scaling aligned the shoulders, elbows, wrists, hips, knees and ankles in each frame. For the drift analysis, a single transformation fitted to the first 20\% of the overlapping interval was held fixed, and the residual rotation was the rotation that best superimposed the two sets of 12 joints in each frame.

\subsubsection{Orientation and flexion}
The primary comparison used the angle between corresponding segment vectors after alignment. Vectors ran from shoulder to elbow, elbow to wrist, hip to knee and knee to ankle on each side. Position differences were the distances between corresponding joints after the same alignment. Means and standard deviations were computed over all valid frames of the three recordings together, pooling frames and the eight segments for orientation and frames and the 12 joints for position. Frames in which the ball overlapped the infant in the image were included. The trunk axis joined the shoulder and hip midpoints. Knee and elbow flexion were computed as 180\dg{} minus the angle between the two vectors from the joint to its neighbouring joints, so that full extension corresponds to zero. Flexion was compared over the last 80\% of the overlapping interval of each recording. Pearson correlations for each side and recording, and the mean and standard deviation of the absolute difference pooled over sides and recordings, summarised flexion. These angles are distinct from the generalised coordinates of the musculoskeletal model.

The post hoc constant rotation of each segment was a least-squares fit between the segment directions of the two estimates.

\subsubsection{Comparison with other estimates}
The two framewise estimates in \hyperref[plate2]{Fig.~2c} used the same infant body model, fitted to keypoints and depth in every second frame or to keypoints alone in every fourth frame. NLF~\cite{sarandi2024}, HMR2.0~\cite{goel2023}, Multi-HMR~2~\cite{fiche2026} and AionHMR~\cite{chatzichristodoulou2025} were applied to each colour frame with their released weights, without fine-tuning or temporal processing. Phone intrinsics were supplied where supported. The 12 joint centres of each estimate, taken from its own body model, were processed with the same time offset, alignment and angle definitions as the full reconstruction. Each method used a single scale factor per recording, given by the median framewise similarity scale against the reference over the first 20\%. The remaining 80\% supplied the comparison after framewise rigid alignment. Uniform scaling leaves angles unchanged.

\subsection{Surface distances and muscle geometry}
Self-contact required a distance of less than 2~cm between surface points of non-adjacent segments. The ball was tracked in colour and depth and modelled as a sphere of its known diameter. For each body surface point, the signed distance to the ball was its distance from the fitted sphere centre minus the sphere radius. A body segment was classified as in contact with the ball if its minimum signed distance was less than 3~cm. Surface maps applied the same criterion to each point. Negative values indicate overlap of the reconstructed surfaces. The support surface was estimated from depth and smoothed over time, with a contact threshold of 4.5~cm. \hyperref[plate3]{Figure~3} uses the full individual surface.

For each pair of the 24 body segments, contact intervals separated by gaps shorter than 0.2~s were merged, and no minimum duration was imposed. Frame fractions for ball direction were computed over frames with a tracked ball position, using contact with any body segment before intervals were merged.

Virtual markers at joint centres and on the fitted surface drove an infant musculoskeletal model derived from EMFANT (D. Kim, H. Kanazawa, Y. Shinomiya and Y. Kuniyoshi, manuscript in preparation) and earlier work~\cite{kanazawa2023}. The model was scaled to the fitted body, and OpenSim inverse kinematics and muscle analysis yielded joint coordinates and the lengths of the model's muscle--tendon units~\cite{delp2007,seth2018}. The full length of each unit is referred to as muscle length throughout.

\subsection{Head-referenced views and directions}
The head frame was computed in each frame from three vertices of the fitted body surface. The left--right axis joined the two ears, and the head direction pointed from their midpoint towards the nose, orthogonal to that axis. A virtual viewpoint 1.5~cm behind and 2~cm above the nose vertex, near the midpoint between the eyes, followed this frame without eye rotation. Views were rendered with an equidistant fisheye projection, in which the image radius is proportional to the angle from the head direction, and each rendered image in \hyperref[plate4]{Fig.~4} spans 110\dg. Where available, the room scan was approximately registered for rendering. Directions were computed to the ball centre and to body-unit centroids. The hand direction in \hyperref[plate4]{Fig.~4} uses the centroid of a unit comprising the wrist and hand. For the wider occupancy maps, surface points outside the head and neck and points on the ball were projected onto a $32\times32$ grid extending to 110\dg{} from the head direction. Each cell took the label of the nearest projected point, and occupancy is the fraction of frames assigned to each group.

\subsubsection{Camera worn on the head}
For the walking child (115.7~s), the phone and head-mounted videos were aligned manually. For the infant in a bouncer (114.1~s), generalised cross-correlation of the audio tracks gave a lag of 0.043~s. The optical axis of the head camera was compared with the prediction obtained by applying a fixed mounting rotation to the reconstructed head.

For the child, features in camera frames sampled every 0.2~s were matched to points in the surroundings reconstructed from phone images and camera poses. An equidistant fisheye model with two radial terms was estimated from the same correspondences. Frames with inliers in fewer than 25 image cells were excluded. Mounting position and rotation were fitted on the first quarter of the recording time (62 located frames). Both estimates share the scene geometry derived from the phone.

For the infant, the camera axis estimated by matching camera images to renderings of the room scan was compared with the predicted axis in 162 frames, after earlier frames had supplied the mounting rotation and the alignment between the phone and the room scan. In a second comparison, the direction of the phone detected in 96 camera images was compared with the direction predicted from the reconstructed head and phone poses.

\subsection{Retrieving similar intervals}
The search in \hyperref[plate1]{Fig.~1}, step 3, used the recording of Supplementary Video~\svBallSearch{} at 30~Hz. Each frame was described by three groups of terms. The first indicated self-contact and ball contact for six body regions (head, trunk and each arm and leg). The second contained the first eight principal components of muscle length changes, each expressed relative to the muscle's mean and scaled by its range between the 1st and 99th percentiles over the recording. The third was the angle of the ball centre from the head direction. A window of 30 frames was valid if the ball was tracked throughout and no frame lay within 0.5~s of a flagged pose discontinuity.

For each group, the distance between two windows was the root mean square over the window of the framewise Euclidean distances. Each group distance was divided by its median over pairs of non-overlapping valid windows, and the three scaled distances were summed. The rank of a pair is the percentage of pairs of non-overlapping valid windows with a smaller distance.

Candidate windows for the first pair contained at least one frame in which a hand was in contact with the ball (within 3~cm) and the ball centre lay within 55\dg{} of the head direction. The two windows had to belong to different runs of windows containing such hand--ball contact and to start at least 15~s apart. The closest pair under these conditions was not displayed, because the hand was not in contact with the ball at the centres of its windows, and the second closest pair is shown. The second pair was the closest pair between windows in two time ranges chosen after viewing the recording. For this pair, the search was repeated with windows of 20 or 40 frames, with five or ten components and with the weight of each group doubled in turn. Joint-angle differences were the mean absolute differences in 22 joint angles of the musculoskeletal model over the window, ranked in the same way.

\subsection{Statistical summaries}
Recordings were summarised separately, except for the pooled means and standard deviations in the comparison with motion capture. The maps in \hyperref[plate3]{Figs~3a} and \hyperref[plate4]{4c} use all 1,792 frames of the example recording, and frames without a tracked ball position count in their denominators without providing evidence about ball contact or occupancy. Frames within recordings are temporally dependent, and no statistical comparisons between children or ages were made.

\section{Declarations}
\noindent\textbf{Acknowledgements.} This work was supported by JST PRESTO (JPMJPR23S4 to H.K.). The author thanks the participating families. The Carnegie Mellon University motion capture database was created with funding from NSF EIA-0196217.

\noindent\textbf{Author contributions.} H.K. designed the study, collected the data, developed the software, performed the analyses and wrote the manuscript.

\noindent\textbf{Competing interests.} The author declares no competing interests.

\noindent\textbf{Data availability.} The recordings contain identifiable images of infants and are not publicly available. Supplementary Videos~1--10 are available as ancillary files. Source data for the figures and reconstructed data will be made available upon peer-reviewed publication, subject to consent and ethical approval.

\noindent\textbf{Code availability.} The analysis code will be made available upon peer-reviewed publication. SMIL is obtained from its authors and is not redistributed. Release of the musculoskeletal model is planned with the separate EMFANT publication.

\noindent\textbf{AI-assisted preparation.} ChatGPT and Claude Code assisted with programming, analysis and preparation of the manuscript. The author is responsible for the content of the manuscript.

\begingroup\small\let\oldthebibliography\thebibliography\renewcommand{\thebibliography}[1]{\oldthebibliography{#1}\setlength{\itemsep}{0pt}\setlength{\parsep}{0pt}}

\endgroup

\clearpage\phantomsection\addcontentsline{toc}{section}{Figures}
\plate{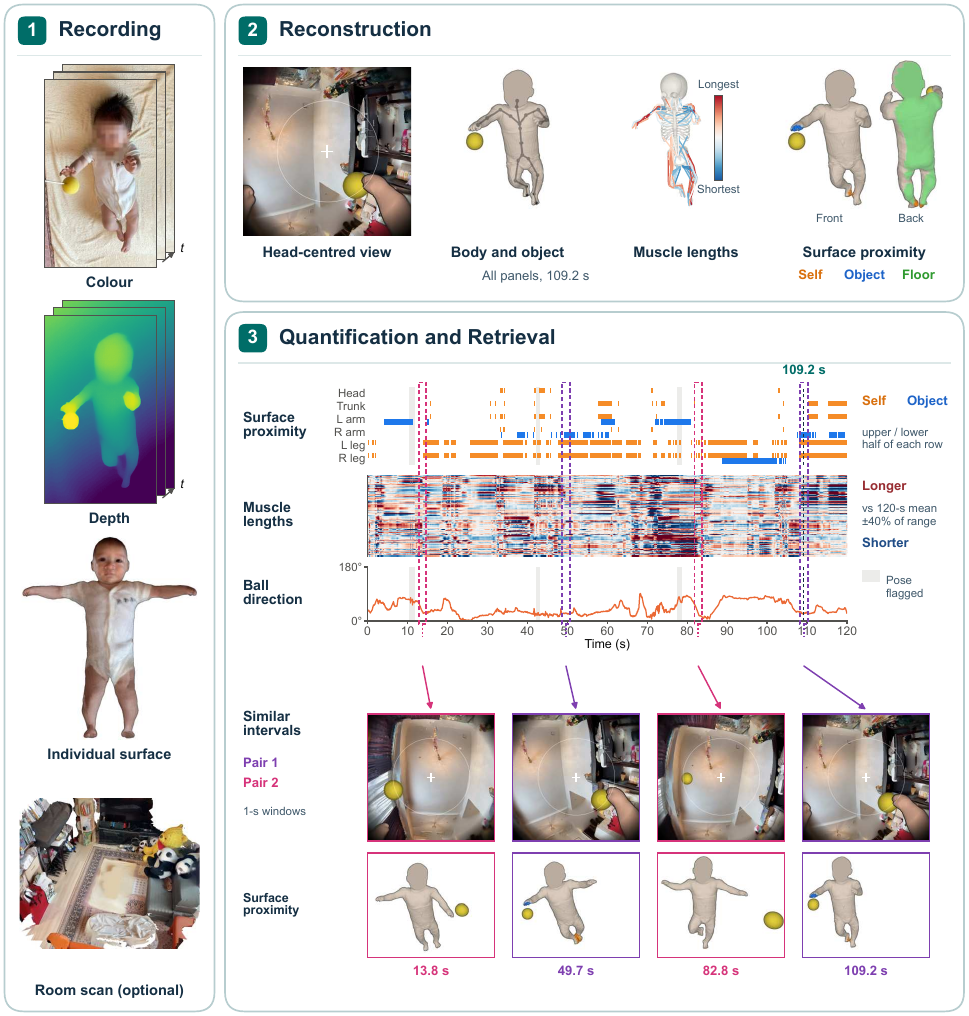}{From one smartphone recording to synchronised estimates}{1}{
\textbf{1. Recording.} A handheld phone records colour and depth images. The depth images supply an individual body surface, and an optional room scan can be added.
\textbf{2. Reconstruction.} All panels show 109.2~s in the recording of Supplementary Video~\svBallSearch. The view along the estimated head direction is followed by the reconstructed body and ball, the 162 muscles coloured by length within each muscle's range over the recording, and surface proximity seen from the front and from behind. The cross marks the head direction and the circle marks 30\dg. Orange marks another body part within 2~cm, blue the ball within 3~cm and green the support surface within 4.5~cm. In the body panels, parts adjacent along the body model's hierarchy were not counted as self-proximity.
\textbf{3. Quantification and Retrieval.} The traces cover the first 120~s. Upper and lower halves of each proximity row indicate self-proximity and ball proximity. Muscle length changes are shown relative to each muscle's 120-s mean, as a percentage of its range between the 1st and 99th percentiles over the recording. The lowest trace gives the angle of the ball centre from the head direction. Grey bands mark intervals excluded because of flagged pose discontinuities. Dashed boxes mark two pairs of similar 1-s windows, and the images below show the head-referenced view and surface proximity at the centre of each window. Times are measured from the start of the analysed recording.}

\plate{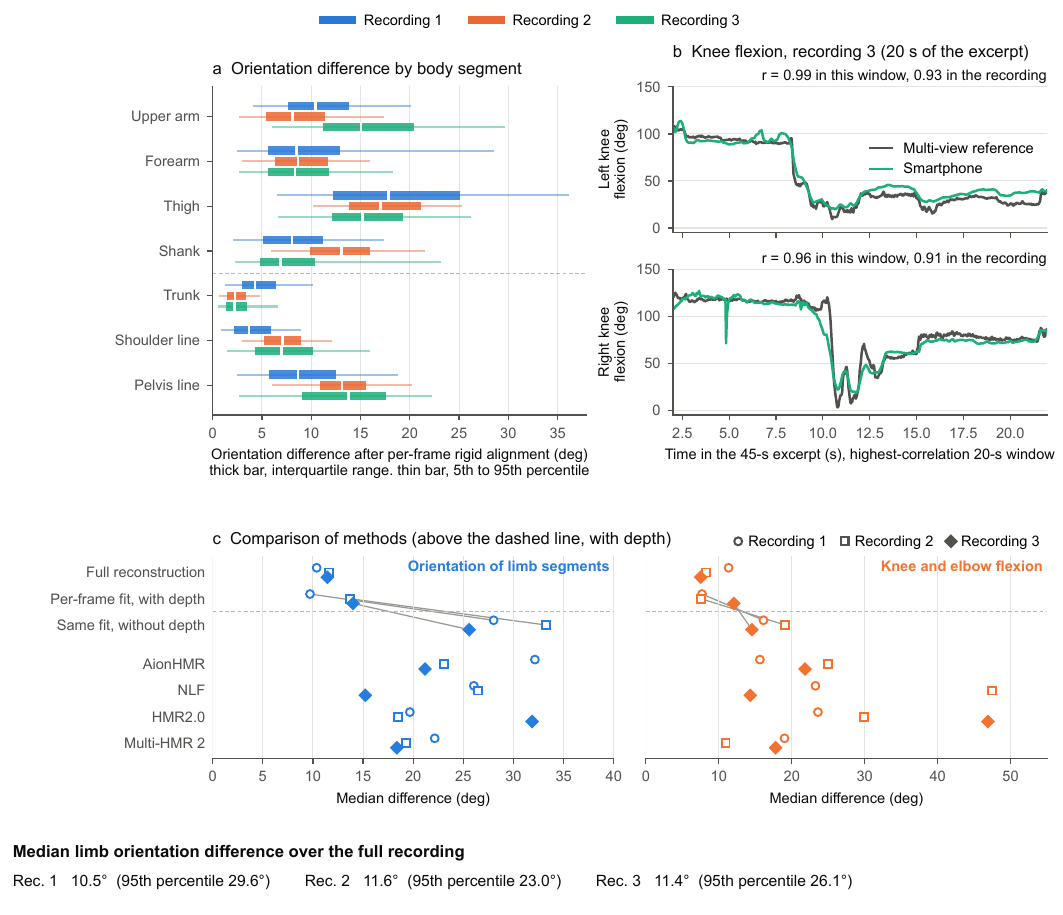}{Agreement with six-camera markerless motion capture}{1}{
\textbf{a} Orientation differences after rigid alignment in each frame in the three recordings compared with motion capture (Recordings 1--3, lasting 200, 120 and 138~s). Thin bars span the 5th to 95th percentiles, thick bars the interquartile range, and white marks indicate the median. Sides are pooled. All frames are included.
\textbf{b} The interval 2--22~s of a 45-s excerpt of Recording 3 was selected for the highest mean correlation across the two knees. Whole-recording correlations were 0.93 and 0.91.
\textbf{c} Median differences in limb orientation and median absolute flexion differences over the last 80\% of each recording. Rows above the dashed line use depth. The two framewise fits sample every second frame with depth and every fourth frame without depth. The four lower rows show publicly available methods that use colour images only. The full reconstruction also uses temporal information. All frames are included. The summary below the plots refers to the whole recordings.}

\plate{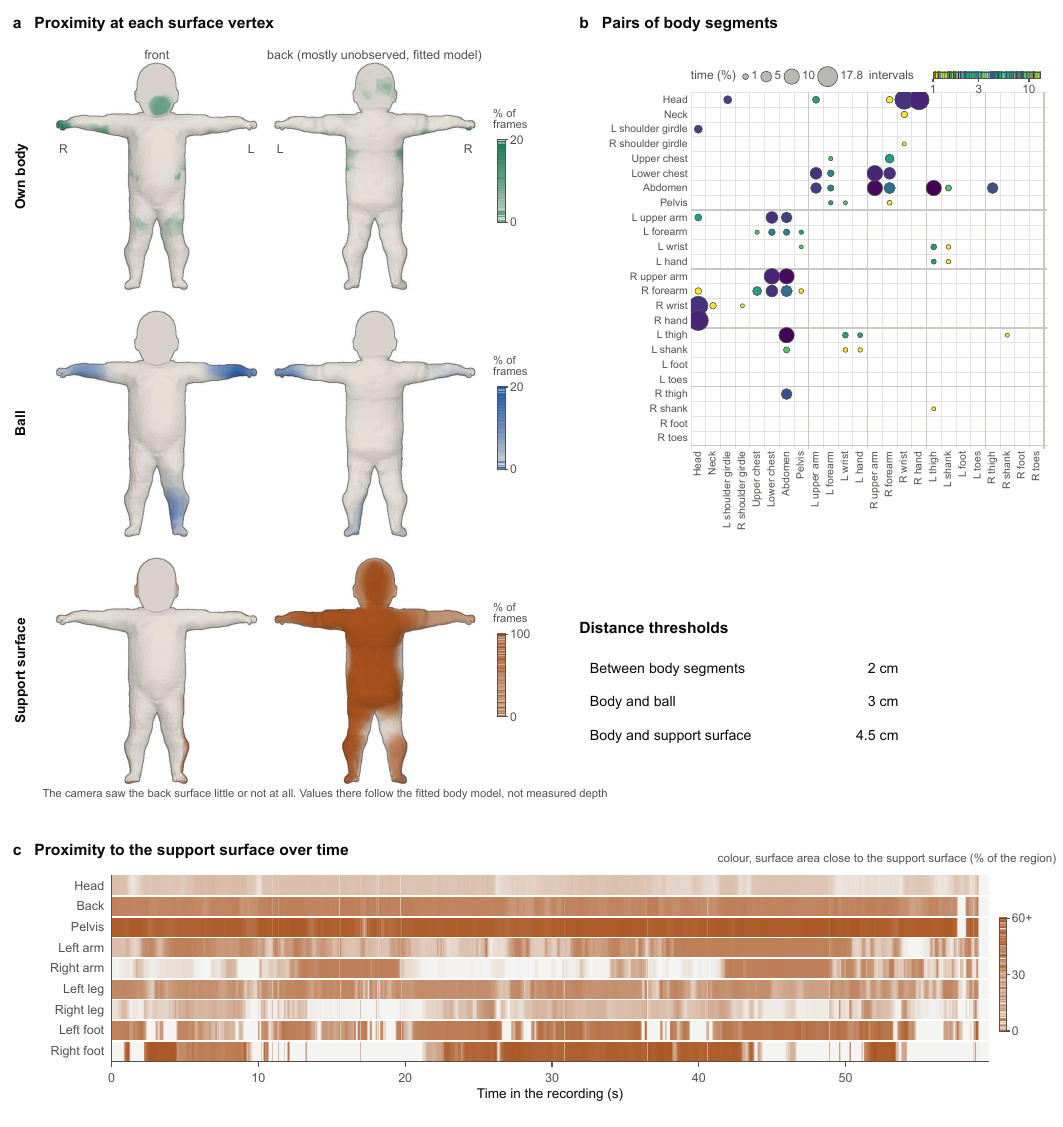}{Proximity across the body surface}{.96}{
Example recording.
\textbf{a} Fraction of frames at each vertex over 60~s. The three rows use separate scales for proximity to another body segment, the ball and the support surface. Ball proximity is expressed as the fraction of all 1,792 frames in which proximity was detected. The ball could not be tracked in 176 frames. Values on hidden surfaces depend on the fitted model.
\textbf{b} Dot area increases linearly with the percentage of time a pair of segments was close, up to the largest value of 17.8\%. Colour gives the number of intervals.

\textbf{c} Fraction of each region's surface near the support surface over time. Thresholds were 2~cm for self-proximity, 3~cm for the ball and 4.5~cm for the support surface.}

\plate{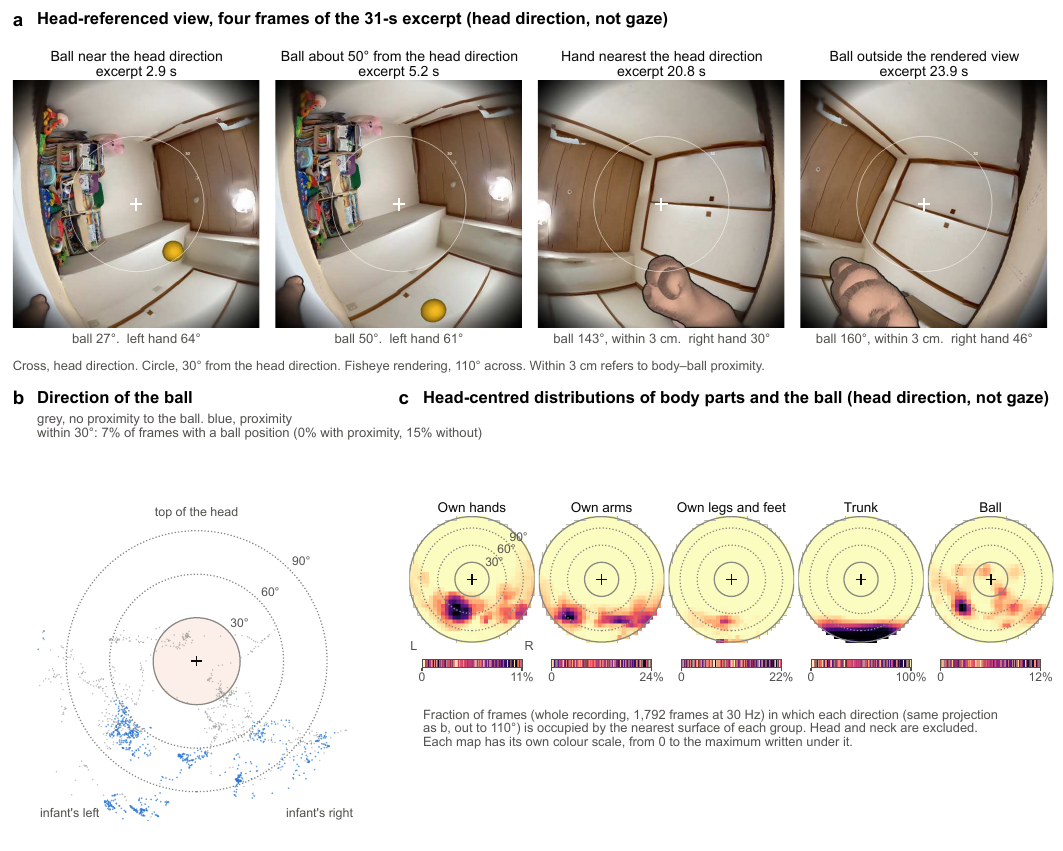}{The scene along the estimated head direction}{1}{
\textbf{a} Four frames from the 31-s excerpt of the example recording show the ball nearest the head direction, the ball near 50\dg{} without body--ball proximity, a hand nearest the head direction and the ball outside the rendered view. Frames with flagged pose errors were excluded from selection. Crosses indicate the head direction and circles mark 30\dg. Each image spans 110\dg{} across.
\textbf{b} Ball direction over the full 60~s, restricted to frames with a tracked ball position. Blue points denote body--ball proximity.
\textbf{c} Fraction of frames in which each grid cell was occupied by the nearest projected surface of the indicated group. Each map extends to 110\dg{} from the head direction and has its own maximum. The views follow the head and do not measure gaze.}

\plate{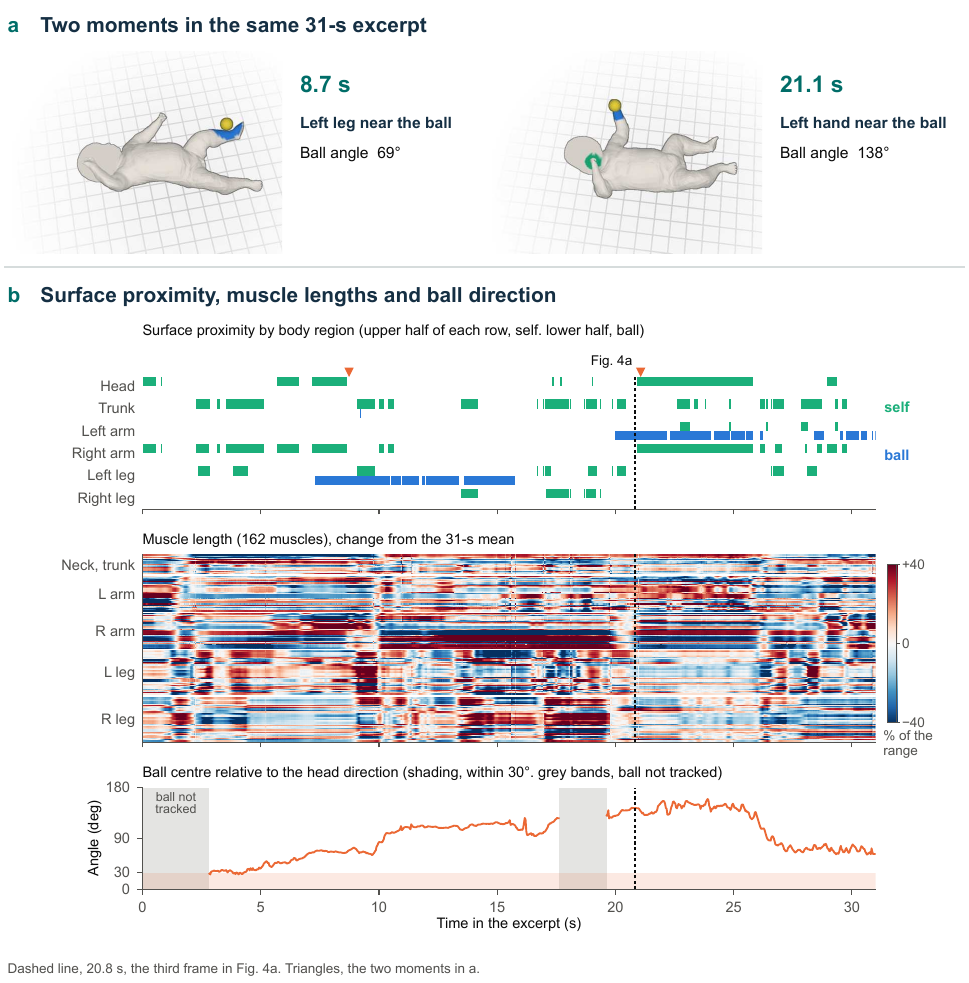}{Synchronised estimates across the body and over time}{1}{
\textbf{a} Two frames of the 31-s excerpt of the example recording. Blue indicates proximity to the ball and green indicates self-proximity. The adult controlled the ball.
\textbf{b} Upper and lower halves of each row indicate self-proximity and ball proximity, respectively. Length changes from each muscle's 31-s mean are expressed as a percentage of the difference between its 99th and 1st percentiles over the full recording. The bottom trace shows ball direction relative to the head. Grey bands in the bottom panel mark intervals when the ball could not be tracked. During these intervals, blank spaces in the ball-proximity rows indicate missing observations. Triangles mark the frames in \textbf{a}. The dashed line marks 20.8~s, the third frame in \hyperref[plate4]{Fig.~4a}. Times are relative to the start of the excerpt, which is also the start of the recording.}

\begin{thebibliography}{10}
\expandafter\ifx\csname url\endcsname\relax
  \def\url#1{\burl{#1}}\fi
\expandafter\ifx\csname urlprefix\endcsname\relax\def\urlprefix{URL }\fi
\providecommand{\bibinfo}[2]{#2}
\providecommand{\eprint}[2][]{\url{#2}}
\providecommand{\doi}[1]{\url{\url{https://doi.org/#1}}}


\bibitem{rochat1997}
\bibinfo{author}{Rochat, P.} \& \bibinfo{author}{Hespos, S.~J.}
\newblock \bibinfo{title}{{Differential rooting response by neonates: evidence
  for an early sense of self}}.
\newblock \emph{\bibinfo{journal}{Early Development and Parenting}}
  \textbf{\bibinfo{volume}{6}}, \bibinfo{pages}{105--112}
  (\bibinfo{year}{1997}).

\bibitem{dimercurio2018}
\bibinfo{author}{DiMercurio, A.}, \bibinfo{author}{Connell, J.~P.},
  \bibinfo{author}{Clark, M.} \& \bibinfo{author}{Corbetta, D.}
\newblock \bibinfo{title}{{A naturalistic observation of spontaneous touches to
  the body and environment in the first 2 months of life}}.
\newblock \emph{\bibinfo{journal}{Frontiers in Psychology}}
  \textbf{\bibinfo{volume}{9}}, \bibinfo{pages}{2613} (\bibinfo{year}{2018}).

\bibitem{haddersalgra2018}
\bibinfo{author}{Hadders-Algra, M.}
\newblock \bibinfo{title}{{Early human motor development: from variation to the
  ability to vary and adapt}}.
\newblock \emph{\bibinfo{journal}{Neuroscience \& Biobehavioral Reviews}}
  \textbf{\bibinfo{volume}{90}}, \bibinfo{pages}{411--427}
  (\bibinfo{year}{2018}).

\bibitem{petersson2003}
\bibinfo{author}{Petersson, P.}, \bibinfo{author}{Waldenstr{\"o}m, A.},
  \bibinfo{author}{F{\aa}hraeus, C.} \& \bibinfo{author}{Schouenborg, J.}
\newblock \bibinfo{title}{{Spontaneous muscle twitches during sleep guide
  spinal self-organization}}.
\newblock \emph{\bibinfo{journal}{Nature}} \textbf{\bibinfo{volume}{424}},
  \bibinfo{pages}{72--75} (\bibinfo{year}{2003}).

\bibitem{khazipov2004}
\bibinfo{author}{Khazipov, R.} \emph{et~al.}
\newblock \bibinfo{title}{{Early motor activity drives spindle bursts in the
  developing somatosensory cortex}}.
\newblock \emph{\bibinfo{journal}{Nature}} \textbf{\bibinfo{volume}{432}},
  \bibinfo{pages}{758--761} (\bibinfo{year}{2004}).

\bibitem{inacio2016}
\bibinfo{author}{In{\'a}cio, A.~R.}, \bibinfo{author}{Nasretdinov, A.},
  \bibinfo{author}{Lebedeva, J.} \& \bibinfo{author}{Khazipov, R.}
\newblock \bibinfo{title}{{Sensory feedback synchronizes motor and sensory
  neuronal networks in the neonatal rat spinal cord}}.
\newblock \emph{\bibinfo{journal}{Nature Communications}}
  \textbf{\bibinfo{volume}{7}}, \bibinfo{pages}{13060} (\bibinfo{year}{2016}).

\bibitem{franchak2021}
\bibinfo{author}{Franchak, J.~M.}, \bibinfo{author}{Scott, V.} \&
  \bibinfo{author}{Luo, C.}
\newblock \bibinfo{title}{{A contactless method for measuring full-day,
  naturalistic motor behavior using wearable inertial sensors}}.
\newblock \emph{\bibinfo{journal}{Frontiers in Psychology}}
  \textbf{\bibinfo{volume}{12}}, \bibinfo{pages}{701343}
  (\bibinfo{year}{2021}).

\bibitem{long2024}
\bibinfo{author}{Long, B.} \emph{et~al.}
\newblock \bibinfo{title}{{The BabyView dataset: high-resolution egocentric
  videos of infants' and young children's everyday experiences}}.
\newblock \bibinfo{howpublished}{Preprint at \url{https://arxiv.org/abs/2406.10447}}
  (\bibinfo{year}{2024}).

\bibitem{gama2025}
\bibinfo{author}{Gama, F.}, \bibinfo{author}{M{\'\i}s{\v{a}}r, M.},
  \bibinfo{author}{Navara, L.}, \bibinfo{author}{Popescu, S.~T.} \&
  \bibinfo{author}{Hoffmann, M.}
\newblock \bibinfo{title}{{Automatic infant 2D pose estimation from videos:
  comparing seven deep neural network methods}}.
\newblock \emph{\bibinfo{journal}{Behavior Research Methods}}
  \textbf{\bibinfo{volume}{57}}, \bibinfo{pages}{280} (\bibinfo{year}{2025}).

\bibitem{sotoodeh2026}
\bibinfo{author}{Sotoodeh, M.~S.} \emph{et~al.}
\newblock \bibinfo{title}{{Automatic pose estimation in newborn infants:
  lessons from the Baby Grow study}}.
\newblock \emph{\bibinfo{journal}{Behavior Research Methods}}
  \textbf{\bibinfo{volume}{58}}, \bibinfo{pages}{82} (\bibinfo{year}{2026}).

\bibitem{chambers2020}
\bibinfo{author}{Chambers, C.} \emph{et~al.}
\newblock \bibinfo{title}{{Computer vision to automatically assess infant
  neuromotor risk}}.
\newblock \emph{\bibinfo{journal}{IEEE Transactions on Neural Systems and
  Rehabilitation Engineering}} \textbf{\bibinfo{volume}{28}},
  \bibinfo{pages}{2431} (\bibinfo{year}{2020}).

\bibitem{groos2022}
\bibinfo{author}{Groos, D.} \emph{et~al.}
\newblock \bibinfo{title}{{Development and validation of a deep learning method
  to predict cerebral palsy from spontaneous movements in infants at high
  risk}}.
\newblock \emph{\bibinfo{journal}{JAMA Network Open}}
  \textbf{\bibinfo{volume}{5}}, \bibinfo{pages}{e2221325}
  (\bibinfo{year}{2022}).

\bibitem{uhlrich2023}
\bibinfo{author}{Uhlrich, S.~D.} \emph{et~al.}
\newblock \bibinfo{title}{{OpenCap: human movement dynamics from smartphone
  videos}}.
\newblock \emph{\bibinfo{journal}{PLoS Computational Biology}}
  \textbf{\bibinfo{volume}{19}}, \bibinfo{pages}{e1011462}
  (\bibinfo{year}{2023}).

\bibitem{peiffer2026}
\bibinfo{author}{Peiffer, J.~D.} \emph{et~al.}
\newblock \bibinfo{title}{{Portable biomechanics laboratory enables clinically
  accessible movement analysis from a handheld smartphone}}.
\newblock \emph{\bibinfo{journal}{npj Digital Medicine}}
  \textbf{\bibinfo{volume}{9}}, \bibinfo{pages}{692} (\bibinfo{year}{2026}).

\bibitem{weng2025}
\bibinfo{author}{Weng, Z.} \emph{et~al.}
\newblock \bibinfo{title}{{Artificial intelligence-powered 3D analysis of
  video-based caregiver-child interactions}}.
\newblock \emph{\bibinfo{journal}{Science Advances}}
  \textbf{\bibinfo{volume}{11}}, \bibinfo{pages}{eadp4422}
  (\bibinfo{year}{2025}).

\bibitem{han2024}
\bibinfo{author}{Han, D.} \emph{et~al.}
\newblock \bibinfo{title}{{Infants' developing environment: integration of
  computer vision and human annotation to quantify where infants go, what they
  touch, and what they see}}.
\newblock \bibinfo{howpublished}{In IEEE International Conference on
  Development and Learning (ICDL), 1--8.
  \url{https://doi.org/10.1109/ICDL61372.2024.10644441}} (\bibinfo{year}{2024}).

\bibitem{joshi2026}
\bibinfo{author}{Joshi, D.}, \bibinfo{author}{Peiffer, J.~D.},
  \bibinfo{author}{Peyton, C.} \& \bibinfo{author}{Cotton, R.~J.}
\newblock \bibinfo{title}{{Markerless motion capture for biomechanical
  whole-body kinematic estimation in infants}}.
\newblock \bibinfo{howpublished}{Preprint at \url{https://arxiv.org/abs/2605.17120}}
  (\bibinfo{year}{2026}).

\bibitem{dardaman2026}
\bibinfo{author}{Dardaman, C.} \emph{et~al.}
\newblock \bibinfo{title}{{Baby mesh recovery enables infant behavior
  identification}}.
\newblock \bibinfo{howpublished}{In IEEE International Conference on
  Development and Learning (ICDL)} (\bibinfo{year}{2026}).

\bibitem{hesse2018}
\bibinfo{author}{Hesse, N.} \emph{et~al.}
\newblock \bibinfo{title}{{Learning an infant body model from RGB-D data for
  accurate full body motion analysis}}.
\newblock \bibinfo{howpublished}{In Medical Image Computing and Computer
  Assisted Intervention (MICCAI), 792--800} (\bibinfo{year}{2018}).

\bibitem{hesse2020}
\bibinfo{author}{Hesse, N.} \emph{et~al.}
\newblock \bibinfo{title}{{Learning and tracking the 3D body shape of freely
  moving infants from RGB-D sequences}}.
\newblock \emph{\bibinfo{journal}{IEEE Transactions on Pattern Analysis and
  Machine Intelligence}} \textbf{\bibinfo{volume}{42}},
  \bibinfo{pages}{2540--2551} (\bibinfo{year}{2020}).

\bibitem{kanazawa2023}
\bibinfo{author}{Kanazawa, H.} \emph{et~al.}
\newblock \bibinfo{title}{{Open-ended movements structure sensorimotor
  information in early human development}}.
\newblock \emph{\bibinfo{journal}{Proceedings of the National Academy of
  Sciences USA}} \textbf{\bibinfo{volume}{120}}, \bibinfo{pages}{e2209953120}
  (\bibinfo{year}{2023}).

\bibitem{lopez2026}
\bibinfo{author}{L{\'o}pez, F.~M.} \emph{et~al.}
\newblock \bibinfo{title}{{Simulating infant first-person sensorimotor
  experience via motion retargeting from babies to humanoids}}.
\newblock \bibinfo{howpublished}{In IEEE International Conference on
  Development and Learning (ICDL). Preprint at
  \url{https://arxiv.org/abs/2604.27583}} (\bibinfo{year}{2026}).

\bibitem{kanazawa2026fetal}
\bibinfo{author}{Kanazawa, H.} \emph{et~al.}
\newblock \bibinfo{title}{{Dynamic whole-body fetal sensorimotor mapping with
  three-dimensional cine MRI}}.
\newblock \bibinfo{howpublished}{Preprint at medRxiv
  \url{https://doi.org/10.64898/2026.11.26.26369024}} (\bibinfo{year}{2026}).

\bibitem{delp2007}
\bibinfo{author}{Delp, S.~L.} \emph{et~al.}
\newblock \bibinfo{title}{{OpenSim: open-source software to create and analyze
  dynamic simulations of movement}}.
\newblock \emph{\bibinfo{journal}{IEEE Transactions on Biomedical Engineering}}
  \textbf{\bibinfo{volume}{54}}, \bibinfo{pages}{1940--1950}
  (\bibinfo{year}{2007}).

\bibitem{seth2018}
\bibinfo{author}{Seth, A.} \emph{et~al.}
\newblock \bibinfo{title}{{OpenSim: simulating musculoskeletal dynamics and
  neuromuscular control to study human and animal movement}}.
\newblock \emph{\bibinfo{journal}{PLoS Computational Biology}}
  \textbf{\bibinfo{volume}{14}}, \bibinfo{pages}{e1006223}
  (\bibinfo{year}{2018}).

\bibitem{sarandi2024}
\bibinfo{author}{S{\'a}r{\'a}ndi, I.} \& \bibinfo{author}{Pons-Moll, G.}
\newblock \bibinfo{title}{{Neural localizer fields for continuous 3D human pose
  and shape estimation}}.
\newblock \bibinfo{howpublished}{In Advances in Neural Information Processing
  Systems (NeurIPS)} (\bibinfo{year}{2024}).

\bibitem{goel2023}
\bibinfo{author}{Goel, S.}, \bibinfo{author}{Pavlakos, G.},
  \bibinfo{author}{Rajasegaran, J.}, \bibinfo{author}{Kanazawa, A.} \&
  \bibinfo{author}{Malik, J.}
\newblock \bibinfo{title}{{Humans in 4D: reconstructing and tracking humans
  with transformers}}.
\newblock \bibinfo{howpublished}{In IEEE/CVF International Conference on
  Computer Vision (ICCV)} (\bibinfo{year}{2023}).

\bibitem{fiche2026}
\bibinfo{author}{Fiche, G.}, \bibinfo{author}{Weinzaepfel, P.},
  \bibinfo{author}{Br{\'e}gier, R.} \& \bibinfo{author}{Baradel, F.}
\newblock \bibinfo{title}{{Multi-HMR 2: multi-person camera-centric human
  detection, mesh recovery and tracking}}.
\newblock \bibinfo{howpublished}{Preprint at \url{https://arxiv.org/abs/2606.14841}}
  (\bibinfo{year}{2026}).

\bibitem{chatzichristodoulou2025}
\bibinfo{author}{Chatzichristodoulou, G.}, \bibinfo{author}{Efthymiou, N.},
  \bibinfo{author}{Filntisis, P.}, \bibinfo{author}{Pavlakos, G.} \&
  \bibinfo{author}{Maragos, P.}
\newblock \bibinfo{title}{{Age-inclusive 3D human mesh recovery for
  action-preserving data anonymization}}.
\newblock \bibinfo{howpublished}{Preprint at \url{https://arxiv.org/abs/2512.05259}}
  (\bibinfo{year}{2025}).

\bibitem{franchak2024}
\bibinfo{author}{Franchak, J.~M.}, \bibinfo{author}{Smith, L.} \&
  \bibinfo{author}{Yu, C.}
\newblock \bibinfo{title}{{Developmental changes in how head orientation
  structures infants' visual attention}}.
\newblock \emph{\bibinfo{journal}{Developmental Psychobiology}}
  \textbf{\bibinfo{volume}{66}}, \bibinfo{pages}{e22538}
  (\bibinfo{year}{2024}).

\bibitem{proske2012}
\bibinfo{author}{Proske, U.} \& \bibinfo{author}{Gandevia, S.~C.}
\newblock \bibinfo{title}{{The proprioceptive senses: their roles in signaling
  body shape, body position and movement, and muscle force}}.
\newblock \emph{\bibinfo{journal}{Physiological Reviews}}
  \textbf{\bibinfo{volume}{92}}, \bibinfo{pages}{1651--1697}
  (\bibinfo{year}{2012}).

\bibitem{agma}
\bibinfo{author}{Soualmi, A.} \emph{et~al.}
\newblock \bibinfo{title}{{AGMA-PESS: a deep learning-based infant pose
  estimator and sequence selector software for general movement assessment}}.
\newblock \emph{\bibinfo{journal}{Frontiers in Pediatrics}}
  (\bibinfo{year}{2024}).

\bibitem{jiang2024}
\bibinfo{author}{Jiang, T.}, \bibinfo{author}{Xie, X.} \& \bibinfo{author}{Li,
  Y.}
\newblock \bibinfo{title}{{RTMW: real-time multi-person 2D and 3D whole-body
  pose estimation}}.
\newblock \bibinfo{howpublished}{Preprint at \url{https://arxiv.org/abs/2407.08634}}
  (\bibinfo{year}{2024}).

\bibitem{loper2015}
\bibinfo{author}{Loper, M.}, \bibinfo{author}{Mahmood, N.},
  \bibinfo{author}{Romero, J.}, \bibinfo{author}{Pons-Moll, G.} \&
  \bibinfo{author}{Black, M.~J.}
\newblock \bibinfo{title}{{SMPL: a skinned multi-person linear model}}.
\newblock \emph{\bibinfo{journal}{ACM Transactions on Graphics}}
  \textbf{\bibinfo{volume}{34}}, \bibinfo{pages}{248} (\bibinfo{year}{2015}).

\bibitem{harsted2019}
\bibinfo{author}{Harsted, S.}, \bibinfo{author}{Holsgaard-Larsen, A.},
  \bibinfo{author}{Hestb{\ae}k, L.}, \bibinfo{author}{Boyle, E.} \&
  \bibinfo{author}{Lauridsen, H.~H.}
\newblock \bibinfo{title}{{Concurrent validity of lower extremity kinematics
  and jump characteristics captured in pre-school children by a markerless 3D
  motion capture system}}.
\newblock \emph{\bibinfo{journal}{Chiropractic \& Manual Therapies}}
  (\bibinfo{year}{2019}).
\end{thebibliography}
\end{document}